\documentclass{article}
\usepackage{iclr2027_conference,times}

\usepackage{amsmath,amsfonts,bm}

\def\eqref#1{equation~\ref{#1}}

\def\1{\bm{1}}

\DeclareMathAlphabet{\mathsfit}{\encodingdefault}{\sfdefault}{m}{sl}
\SetMathAlphabet{\mathsfit}{bold}{\encodingdefault}{\sfdefault}{bx}{n}

\usepackage{amsmath,amssymb,amsthm,mathtools,bm}
\usepackage{graphicx}
\usepackage{booktabs}
\usepackage{array}
\usepackage{float}
\usepackage{xcolor}
\usepackage{microtype}
\usepackage{hyperref}
\usepackage{url}

\definecolor{tbdorange}{RGB}{190,100,0}

\newcommand{\Full}{Full}
\newcommand{\Light}{Light}

\newcommand{\PAA}{\textsc{PAA}}
\newcommand{\OMR}{\textsc{OMR}}
\newcommand{\method}{ProFiMoE}
\newcommand{\Rset}{\mathcal{R}}
\newcommand{\Fset}{\mathcal{F}}
\newcommand{\Lset}{\mathcal{L}}

\newtheorem{proposition}{Proposition}

\title{\method: Promotion-Aware Multi-Fidelity\\Inference for Mixture-of-Experts Models}

\author{%
  Zukang Xu$^{1}$\thanks{Equal contribution.}\quad
  Xinpei Gao$^{1}$\footnotemark[1]\quad
  Xing Hu$^{1}$\\
  Zhe Jiang$^{2}$\quad Xin Si$^{2}$\quad
  Dawei Yang$^{1}$\thanks{Corresponding author: \texttt{dawei.yang@houmo.ai}.}\\[3pt]
  $^{1}$Houmo AI\qquad $^{2}$Southeast University
}

\iclrfinalcopy
\AtBeginDocument{\pagestyle{plain}}

\begin{document}
\maketitle

\begin{abstract}
Sparse mixture-of-experts (MoE) models expand parameter capacity while routing each token through only a small subset of experts. Existing post-routing compression methods further reduce inference cost, but typically retain a binary execution space in which each routed expert either runs in Full or contributes nothing. We study a richer \emph{full-or-light} execution space, where experts not assigned Full computation still execute a low-cost Light Subnet. This changes the allocation objective: once a nonzero Light response is available, an expert's Full Contribution no longer reflects the marginal value of upgrading it from Light to Full.
We formalize this marginal value as Promotion Utility and introduce \textbf{ProFiMoE}, a post-routing multi-fidelity inference framework for frozen pretrained MoE models. ProFiMoE combines Promotion-Aware Allocation (PAA), which estimates Promotion Utility before Full execution and adaptively assigns Full/Light fidelity, with Observed-Mass Rescaling (OMR), which calibrates the resulting mixed-fidelity aggregate using Prefix Coverage. We further analytically characterize the promotion residual, equal-cost cumulative allocation, Promotion-Utility proxy error, and first-order OMR correction.Across three MoE architectures and effective FFN pruning ratios from 10\% to 60\%, ProFiMoE consistently improves quality under matched channel-equivalent FFN budgets, with the largest gains under aggressive compression. At 50\% and 60\% pruning, ProFiMoE improves the seven-task average over ACE by 2.83 and 2.81 points on Qwen3, while achieving gains up to 0.81 points on Qwen3.6 and 1.25 points on Gemma4. On an NVIDIA A100, ProFiMoE further achieves up to 50.7\% lower TTFT and 22.7\% lower TPOT relative to the BF16 baseline at 60\% effective FFN pruning.
\end{abstract}

\section{Introduction}
\label{sec:intro}

Sparse mixture-of-experts (MoE) models control per-token computation by routing each input to only a small subset of experts, enabling large parameter capacity without activating the full model for every token \citep{shazeer2017outrageously,lepikhin2021gshard,fedus2022switch}. However, this sparsity largely stops at expert selection: once an expert is routed, its full feed-forward network is typically evaluated. Existing post-routing compression methods further reduce computation by skipping selected routed experts, but this still yields a binary execution decision: each routed expert either executes in full or contributes nothing to the current token \citep{lu2024notall,zhao2025adak,lasby2025reap,liu2026aimer}. We refer to this conventional execution space as \emph{full-or-zero}.

\begin{figure}[t]
  \centering
  \includegraphics[width=\linewidth]{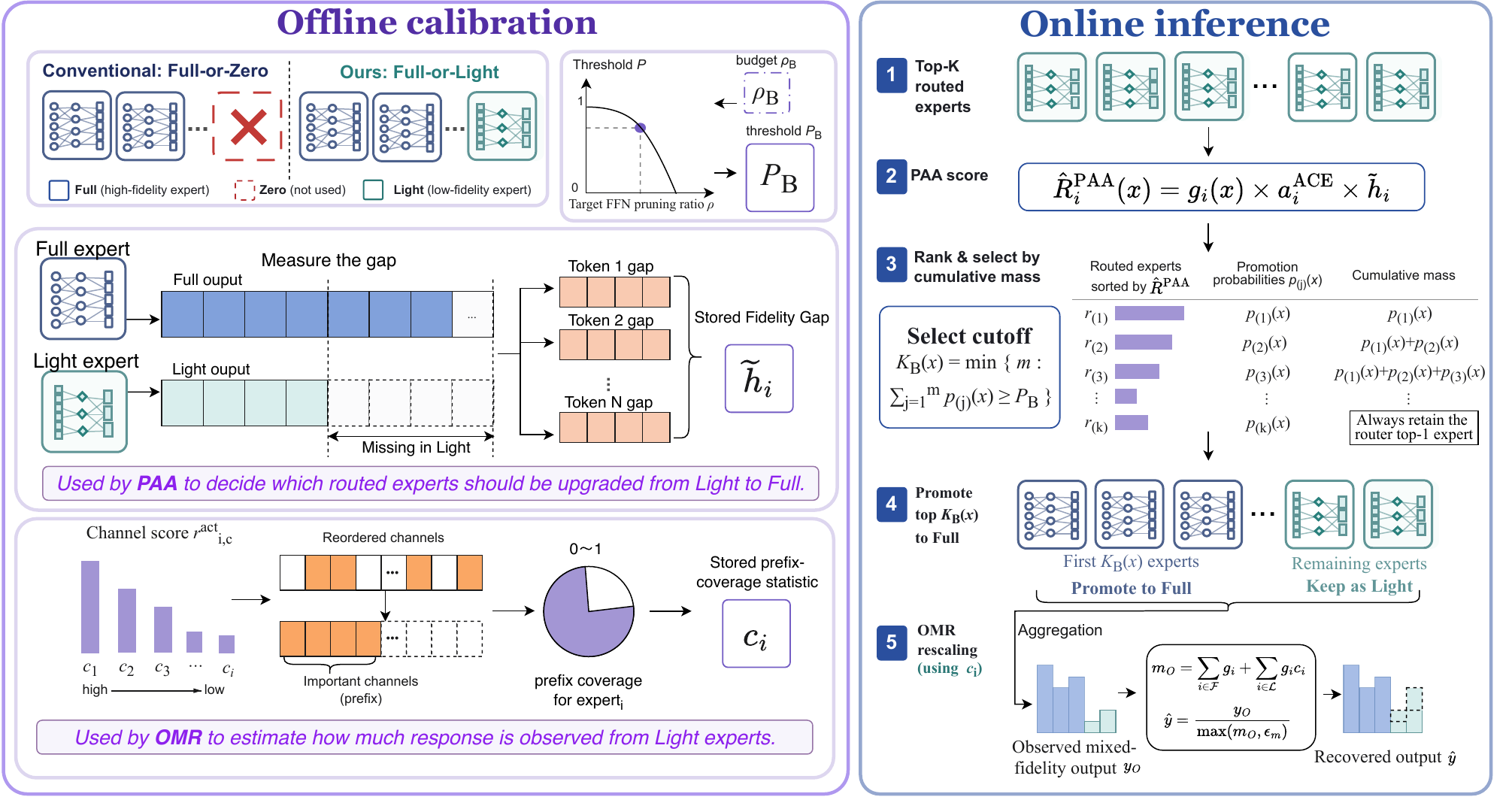}
  \caption{
Overview of \method.
Offline calibration constructs Light Subnets and estimates Fidelity Gap
and Prefix Coverage. Online, \PAA\ allocates Full/Light execution via
promotion utility and cumulative Top-$P$, while \OMR\ rescales the
mixed-fidelity output using estimated Observed Mass.
}
  \label{fig:overview}
  \vspace{-6mm}
\end{figure}

The full-or-zero abstraction leaves an intermediate execution regime unexplored: a routed expert may not require full computation, yet discarding its response entirely can discard useful token-specific information. Instead of deciding only whether a routed expert executes, we consider how faithfully it should execute. For experts that are not assigned Full computation, we retain a compact \emph{Light Subnet} formed from a subset of informative intermediate channels, reusing the pretrained weights and current token activations. This yields a \emph{full-or-light} execution space in which every routed expert preserves a token-specific response, while only selected experts incur the cost of full-width execution.

This richer execution space changes the allocation objective. Under full-or-zero inference, selecting an expert determines whether its routed response is present, so the expert's full-response contribution is a natural importance signal. Under full-or-light inference, however, the Light Subnet has already contributed a partial response. The relevant quantity is therefore no longer the expert's total contribution, but the additional response recovered by upgrading it from \Light\ to \Full. We call this marginal quantity \emph{Promotion Utility}. Consequently, an expert with a large Full response may require little promotion if its Light Subnet is already faithful, while another expert with a smaller Full response may deserve promotion when \Light\ execution misses a substantial component. Promotion Utility, rather than full contribution alone, is therefore the allocation objective induced by full-or-light execution.

We instantiate this principle in \method, a post-routing multi-fidelity framework for frozen pretrained MoE models. \method\ leaves the pretrained router unchanged and introduces a second-stage fidelity allocation over the routed experts. Offline, it reorders each expert's informative intermediate channels into a contiguous prefix, yielding a structure-aligned Light Subnet while preserving the original Full Expert exactly. It also calibrates two complementary statistics: the \emph{Fidelity Gap}, which characterizes the expected Light-to-Full discrepancy, and \emph{Prefix Coverage}, which estimates how much response mass remains observable under Light execution. Online, \emph{Promotion-Aware Allocation} (\PAA) combines a routed full-contribution prior with the calibrated Fidelity Gap to estimate each expert's Promotion Utility. A cumulative Top-$P$ rule ranks experts by Promotion Utility and promotes the smallest prefix whose cumulative utility reaches the requested budget.

The full-or-light execution space also changes the form of the aggregated expert response. Unlike full-or-zero execution, where skipped experts contribute nothing, Light Experts retain only a partial response, which can systematically attenuate the scale of the mixed-fidelity aggregate. We therefore introduce \emph{Observed-Mass Rescaling} (\OMR), which uses calibration-derived Prefix Coverage to estimate the fraction of routed response mass preserved under the current Full/Light assignment and rescales the aggregate to correct its leading scale distortion. \PAA\ and \OMR\ address complementary aspects of multi-fidelity inference: \PAA\ determines where Full computation is most valuable, while \OMR\ calibrates the response produced by the resulting fidelity mixture.

Figure~\ref{fig:overview} summarizes the resulting offline-to-online pipeline. Together, these components turn post-routing MoE compression from a binary expert-retention problem into a token-adaptive fidelity-allocation problem. Our main contributions are as follows.
\begin{itemize}
  \item We formulate post-routing MoE compression as a full-or-light fidelity-allocation problem and identify Promotion Utility---the additional response recovered by upgrading a routed expert from \Light\ to \Full---as the relevant marginal allocation objective.
  \item We introduce \method, a training-free multi-fidelity inference framework for frozen pretrained MoE models. \method\ preserves the pretrained router and Full Expert functions, while combining structure-aligned Light Subnets, \emph{Promotion-Aware Allocation}, and \emph{Observed-Mass Rescaling} to allocate and calibrate mixed-fidelity expert execution.
  \item We analytically characterize the residual induced by omitted Promotion Utility, the minimum-cardinality property of cumulative promotion under equal upgrade costs, and the rescaling error of \OMR. Across three MoE architectures and multiple compression budgets, \method\ consistently improves the quality--budget trade-off over existing post-routing compression baselines, with the largest gains under aggressive compression.
\end{itemize}

\section{Related Work}
\label{sec:related}

\paragraph{Efficient MoE inference and expert selection.}
Sparse MoE models limit per-token computation by routing each input to a small expert subset \citep{shazeer2017outrageously}. GShard, Switch Transformer, and ST-MoE establish this paradigm through distributed sharding, simplified routing, and stable sparse training \citep{lepikhin2021gshard,fedus2022switch,zoph2022stmoe}. Subsequent systems adapt routed computation to token difficulty, router confidence, layer sensitivity, or a global budget \citep{huang2024harder,zhao2025adak,guo2025dynmoe,liu2026allocmoe}. These methods primarily decide which experts enter the active set. Post-routing approaches instead retain the pretrained router and reduce the active set using routing frequency, activation statistics, or estimated contribution \citep{lu2024notall,xie2024moepruner,lasby2025reap,liu2026aimer}. Their execution decision is typically full-or-zero. \method\ expands the action space after routing: every selected expert remains active, but each executes through either its Full Expert or its Light Subnet. ACE \citep{xu2026aceadaptivecalibrationfreeexpert} supplies the structural full-contribution prior used in our experiments; \PAA\ combines this prior with upgrade necessity and ranks experts by the marginal value of promotion.

\paragraph{Intra-expert compression and multi-fidelity execution.}
Intra-expert compression reduces the cost of each expert rather than the number of experts executed. One-shot pruning reconstructs compressed responses or compensates for removed channels while retaining matrix-friendly structure \citep{frantar2023sparsegpt,an2024flap}; MoE-specific methods allocate nonuniform expert capacity, exploit layer-wise redundancy, or combine expert-aware quantization with online reduction \citep{bai2025diep,huang2025mixture}. These approaches generally install one compressed representation at a fixed fidelity. Conditional-computation models instead expose several computation levels: CoLT5 assigns expensive feed-forward and attention paths to selected tokens \citep{ainslie2023colt5}, and Mixture of Nested Experts learns nested expert sizes along a compute--accuracy frontier \citep{jain2024mixture}. \method\ brings multi-fidelity execution to frozen, pretrained MoE experts. A function-preserving channel permutation exposes a contiguous Light Subnet inside every Full Expert, allowing fidelity to be assigned independently for each routed expert and token.

\paragraph{Information preservation and output rescaling.}
Compression changes both the magnitude and direction of the model response. Reconstruction-based pruning and bias compensation adapt the retained computation after parameters or channels are removed \citep{frantar2023sparsegpt,an2024flap}, while token reorganization preserves low-priority visual information by fusing representations instead of deleting them \citep{liang2022evit}. In expert skipping, gate renormalization rescales the surviving expert outputs; the skipped experts contribute no token-specific observation. \method\ retains a partial response from every routed expert through Light execution. This makes output correction an observed-mass problem: \PAA\ decides which partial responses should be upgraded, and \OMR\ rescales the resulting Full/Light aggregate using calibrated Prefix Coverage. The separation of promotion and rescaling is specific to a mixed-fidelity execution space and distinguishes \method\ from both expert removal and static compressed-expert replacement.

\section{Method}
\label{sec:method}

\subsection{Overview}

\method\ is a post-routing multi-fidelity framework for frozen pretrained MoE models. It leaves the pretrained router and Full Expert functions unchanged, and converts a routed MoE layer from binary expert execution into token-adaptive Full/Light execution. Consider a layer with $N$ experts indexed by $i\in\{1,\ldots,N\}$. For token state $x\in\mathbb{R}^{d}$, where $d$ is the model hidden dimension, the pretrained router selects a set $\Rset(x)$ of $k$ experts and produces nonnegative normalized gates $g_i(x)$ with $\sum_{i\in\Rset(x)}g_i(x)=1$. Let $f_i(x)\in\mathbb{R}^{d}$ be the Full Expert output and $y^*(x)$ the corresponding routed output:
\begin{equation}
  y^*(x)=\sum_{i\in\Rset(x)} g_i(x)f_i(x).
  \label{eq:full-output}
\end{equation}

For each routed expert, a fidelity variable $M_i(x)\in\{0,1\}$ chooses between the Full Expert ($M_i=1$) and a width-$S$ Light Subnet ($M_i=0$); when $x$ is fixed, we write $M_i$ for $M_i(x)$. Here, $d_{\mathrm{ff}}$ denotes the intermediate width of the Full Expert, $S<d_{\mathrm{ff}}$ is the Light Subnet width, and $f_i^S(x)$ denotes its output. Collecting the assignments into the mask $M=(M_i(x))_{i\in\Rset(x)}$, we denote the resulting mixed-fidelity observation by $y_O(x,M)$:
\begin{equation}
  y_O(x,M)=\sum_{i\in\Rset(x)} g_i(x)\big[M_i f_i(x)+(1-M_i)f_i^S(x)\big].
  \label{eq:observed-output}
\end{equation}
We denote its residual relative to Full execution by $r(x,M)$:
\begin{equation}
  r(x,M)=y^*(x)-y_O(x,M)
  =\sum_{i\in\Rset(x):M_i=0}g_i(x)\big[f_i(x)-f_i^S(x)\big].
  \label{eq:residual}
\end{equation}

The residual in Eq.~(\ref{eq:residual}) exposes the quantity that allocation should preserve. Under full-or-zero execution, adding expert $i$ recovers $g_i(x)f_i(x)$. We denote the magnitude of this Full Contribution by $C_i(x)$:
\begin{equation}
  C_i(x)=g_i(x)\lVert f_i(x)\rVert_2.
\end{equation}
Under full-or-light execution, promotion adds only $g_i(x)\big(f_i(x)-f_i^S(x)\big)$. We define its magnitude as the Promotion Utility $R_i(x)$:
\begin{equation}
  R_i(x)=g_i(x)\lVert f_i(x)-f_i^S(x)\rVert_2.
  \label{eq:promotion-utility}
\end{equation}
With $\epsilon>0$ as a numerical stabilizer, we denote the normalized Light-to-Full discrepancy by the Fidelity Gap $\eta_i(x)$:
\begin{equation}
  \eta_i(x)=\frac{\lVert f_i(x)-f_i^S(x)\rVert_2}{\lVert f_i(x)\rVert_2+\epsilon}.
  \label{eq:fidelity-gap}
\end{equation}
Up to the stabilizer $\epsilon$, $R_i(x)=C_i(x)\eta_i(x)$. This factorization shows that the benefit of promoting expert $i$ depends on both the magnitude of its Full response and the fraction of that response missed by Light execution. A routed expert may have a large Full Contribution but require little additional computation when its Light approximation is already faithful; conversely, an expert with a more modest Full Contribution may deserve promotion when Light execution misses a large fraction of its response. Thus, Promotion Utility ranks Light-to-Full upgrades by their marginal benefit, whereas Full Contribution measures only the magnitude of the Full response. Since evaluating $R_i(x)$ exactly would already require both fidelities, \PAA\ estimates its two factors before expert execution.

Figure~\ref{fig:overview} summarizes the two-stage pipeline. Offline Calibration constructs contiguous Light Subnets, estimates expert-level Fidelity Gaps and Prefix Coverage, and maps each target channel-equivalent FFN budget to a promotion threshold. Online, \PAA\ assigns Full/Light fidelity from estimated Promotion Utility, and \OMR\ rescales the resulting mixed-fidelity aggregate from its estimated Observed Mass.

\subsection{Offline Calibration}

Offline Calibration prepares the structures and statistics required for online fidelity allocation. It serves three purposes: constructing a contiguous Light Subnet for each expert, estimating the expert-level statistics used by \PAA\ and \OMR, and calibrating the mapping from a target channel-equivalent FFN budget to the promotion threshold used online.

\subsubsection{Structure-Aligned Light Subnet Construction}

For a SwiGLU expert, let $W_{g,i},W_{u,i}\in\mathbb{R}^{d_{\mathrm{ff}}\times d}$ be the gate and up-projection matrices, and let $W_{d,i}\in\mathbb{R}^{d\times d_{\mathrm{ff}}}$ be the down-projection matrix. Its Full Expert output is
\begin{equation}
  f_i(x)=W_{d,i}\big[\operatorname{SiLU}(W_{g,i}x)\odot (W_{u,i}x)\big].
  \label{eq:swiglu}
\end{equation}
Let $\mathcal{D}_{\mathrm{cal}}$ be the calibration set, and let $c\in\{1,\ldots,d_{\mathrm{ff}}\}$ index an intermediate channel. We define the routed channel score $r^{\mathrm{act}}_{i,c}$ from its typical activation and its transmission through the down projection:
\begin{equation}
  r^{\mathrm{act}}_{i,c}=
  \mathbb{E}_{x\sim\mathcal{D}_{\mathrm{cal}}\mid i\in\Rset(x)}
  \left[\left|\operatorname{SiLU}(W_{g,i}x)_c(W_{u,i}x)_c\right|\right]
  \lVert W_{d,i}[:,c]\rVert_2.
  \label{eq:channel-score}
\end{equation}
Let $z_{i,c}(x)=\operatorname{SiLU}(W_{g,i}x)_c(W_{u,i}x)_c$ denote the post-SwiGLU activation of channel $c$. The expectation term $\mathbb{E}[|z_{i,c}(x)|]$ measures its average activation magnitude on tokens routed to expert $i$, while $\lVert W_{d,i}[:,c]\rVert_2$ measures how strongly one unit of that activation is projected into the output space. Their product equals the expected norm of channel $c$'s individual output contribution, $\mathbb{E}[\lVert W_{d,i}[:,c]z_{i,c}(x)\rVert_2]$. Thus, $r^{\mathrm{act}}_{i,c}$ ranks channels by their expected individual contribution to the expert output on tokens routed to expert $i$, which we use to construct the Light Subnet.

Let $\pi_i$ sort channels in descending $r^{\mathrm{act}}_{i,c}$. We apply the same permutation to both input projections and the matching column permutation to the down projection:
\begin{equation}
  W_{g,i}\leftarrow W_{g,i}[\pi_i,:],\quad
  W_{u,i}\leftarrow W_{u,i}[\pi_i,:],\quad
  W_{d,i}\leftarrow W_{d,i}[:,\pi_i].
  \label{eq:channel-reordering}
\end{equation}
Because SwiGLU acts independently along the intermediate-channel dimension, applying the same permutation to the gate and up projections and the matching column permutation to the down projection is function preserving: the Full Expert output remains exactly unchanged. After reordering, we relabel the channels and their scores by the new positions, so the first $S$ channels form the contiguous prefix $\mathcal{C}_i^S=\{1,\ldots,S\}$, and define
\begin{equation}
  f_i^S(x)=W_{d,i}[:,\mathcal{C}_i^S]
  \left[
  \operatorname{SiLU}(W_{g,i}[\mathcal{C}_i^S,:]x)
  \odot W_{u,i}[\mathcal{C}_i^S,:]x
  \right].
  \label{eq:light-expert}
\end{equation}
Thus each Light Subnet is embedded directly in its Full Expert, reuses the original parameters and token activations, and executes as a contiguous width-$S$ dense GEMM. The construction introduces no retraining and preserves the Full Expert function exactly.

\subsubsection{Calibrating the Fidelity Gap and Prefix Coverage}

\PAA\ needs upgrade information before running both fidelities. We denote the mean Fidelity Gap over calibration tokens routed to expert $i$ by $h_i^{\mathrm{FG}}$:
\begin{equation}
  h_i^{\mathrm{FG}}=
  \mathbb{E}_{x\sim\mathcal{D}_{\mathrm{cal}}\mid i\in\Rset(x)}[\eta_i(x)].
  \label{eq:calibration-gap}
\end{equation}
Routing frequencies can be highly imbalanced, so the empirical Fidelity Gap of rarely observed experts can be noisy. We therefore shrink each expert estimate toward the corresponding layer mean according to its calibration support. Let $N_i$ be the number of calibration tokens routed to expert $i$, let $\ell(i)$ denote its layer, and let $\bar h_{\ell(i)}$ be the mean Fidelity Gap in that layer. Given a shrinkage scale $\tau>0$, let $\lambda_i$ denote the expert-specific shrinkage weight and $\widetilde h_i$ the stored Fidelity Gap estimate:
\begin{equation}
  \widetilde h_i=\lambda_i h_i^{\mathrm{FG}}+(1-\lambda_i)\bar h_{\ell(i)},
  \qquad \lambda_i=\frac{N_i}{N_i+\tau},
  \label{eq:shrinkage}
\end{equation}
Experts with abundant routed calibration tokens retain their expert-specific estimate, whereas sparsely observed experts rely more strongly on the layer-level statistic. The stored $\widetilde h_i$ is the expert-level Fidelity Gap used by \PAA\ to modulate promotion.

\OMR\ uses a distinct statistic. We denote the fraction of offline channel-importance mass retained by the Light Subnet as its Prefix Coverage $c_i$:
\begin{equation}
  c_i=\frac{\sum_{c\in\mathcal{C}_i^S}r^{\mathrm{act}}_{i,c}}
  {\sum_{c=1}^{d_{\mathrm{ff}}}r^{\mathrm{act}}_{i,c}+\epsilon}.
  \label{eq:prefix-coverage}
\end{equation}
Prefix Coverage $c_i$ measures the fraction of offline channel-importance mass retained by the Light Subnet. We use it as a calibration-derived proxy for the fraction of the Full response that remains observable under Light execution. The two statistics serve distinct roles. The stored Fidelity Gap $\widetilde h_i$ is estimated from paired Full/Light outputs and characterizes how much of expert $i$'s response is typically missed by Light execution; \PAA\ therefore uses it to estimate the value of promotion. Prefix Coverage $c_i$, in contrast, serves as the observable-fraction proxy used by \OMR. Thus, Fidelity Gap governs allocation, whereas Prefix Coverage governs output calibration.

\subsubsection{Budget-to-Coverage Calibration}

The cumulative Top-$P$ threshold controls promotion-score coverage rather than computation directly. We therefore calibrate the threshold $P_B$ so that its expected Full/Light assignment matches a requested channel-equivalent FFN budget. For a target budget setting $B$, let $\rho_B$ be the requested effective FFN pruning ratio and $P_B$ the promotion-coverage threshold used online. Each token has $k=|\Rset(x)|$ routed experts. Because every Light Subnet still evaluates $S$ channels, the resulting cost depends on how many of these $k$ experts are promoted. We denote the channel-equivalent FFN cost of mask $M$ by $C(M)$ and the incremental cost of one promotion by $\Delta C=d_{\mathrm{ff}}-S$:
\begin{equation}
  C(M)=\sum_{i\in\Rset(x)}\big[M_i d_{\mathrm{ff}}+(1-M_i)S\big],
  \qquad \Delta C=d_{\mathrm{ff}}-S,
  \label{eq:cost}
\end{equation}
The corresponding effective FFN pruning ratio $\rho_{\mathrm{FFN}}(M)$ is
\begin{equation}
  \rho_{\mathrm{FFN}}(M)=1-\frac{C(M)}{k d_{\mathrm{ff}}}.
  \label{eq:prune-ratio}
\end{equation}
This ratio measures channel-equivalent FFN reduction and is used as the budget proxy throughout the paper; it does not by itself imply an equivalent wall-clock speedup.

For a candidate threshold $P\in(0,1]$, let $M_P(x)$ denote the final Full/Light mask produced at threshold $P$, including the router top-1 inclusion defined below. For each target $\rho_B$, we search over $P$ on the calibration workload and choose $P_B$ such that
\begin{equation}
  \mathbb{E}_{x\sim\mathcal{D}_{\mathrm{cal}}}
  \left[\rho_{\mathrm{FFN}}\big(M_{P_B}(x)\big)\right]\approx\rho_B.
  \label{eq:budget-calibration}
\end{equation}
We fix the calibrated map $\rho_B\mapsto P_B$ for evaluation. The resulting fixed map converts a requested channel-equivalent FFN reduction into the promotion-score coverage used by \PAA\ at inference time.

\subsection{Online Inference}

\subsubsection{Promotion-Aware Allocation (\PAA)}

Equation~(\ref{eq:promotion-utility}) factorizes Promotion Utility into Full Contribution and Fidelity Gap. \PAA\ estimates both factors before expert execution. For token $x$, the pretrained router returns $\{(i,g_i(x))\}_{i\in\Rset(x)}$. Let $a_i^{\mathrm{ACE}}$ denote the stored expert-level contribution prior from ACE \citep{xu2026aceadaptivecalibrationfreeexpert}. We combine this prior with the current router gate to estimate Full Contribution:
\begin{equation}
  \widehat C_i(x)=g_i(x)a_i^{\mathrm{ACE}}.
  \label{eq:paa-contribution}
\end{equation}
Combining this token-conditioned contribution proxy with the calibrated Fidelity Gap $\widetilde h_i$ gives the estimated Promotion Utility
\begin{equation}
  \widehat R_i^{\mathrm{PAA}}(x)
  =\widehat C_i(x)\widetilde h_i
  =g_i(x)a_i^{\mathrm{ACE}}\widetilde h_i.
  \label{eq:paa-utility}
\end{equation}
The resulting score is high when the router assigns substantial mass to an expert, its stored contribution prior is large, and Light execution is expected to incur a large Fidelity Gap. \PAA\ uses $\widehat R_i^{\mathrm{PAA}}(x)$ as a pre-execution proxy for the response recovered by promotion.

We normalize the estimated Promotion Utilities over the routed set to obtain the promotion score $p_i(x)$:
\begin{equation}
  p_i(x)=\frac{\widehat R_i^{\mathrm{PAA}}(x)}
  {\sum_{j\in\Rset(x)}\widehat R_j^{\mathrm{PAA}}(x)+\epsilon},
  \label{eq:paa-score}
\end{equation}
After sorting $p_i(x)$ in descending order as $p_{(1)}(x)\geq\cdots\geq p_{(k)}(x)$, \PAA\ selects the shortest prefix whose cumulative score reaches $P_B$:
\begin{equation}
  K_B(x)=\min\left\{m\in\{1,\ldots,k\}:\sum_{j=1}^{m}p_{(j)}(x)\geq P_B\right\}.
  \label{eq:cumulative-top-p}
\end{equation}
The first $K_B(x)$ experts form $\Fset(x)$ and execute in \Full; the remainder form $\Lset(x)$ and execute in \Light. Concentrated promotion mass reaches $P_B$ with fewer Full Experts, while diffuse mass allocates Full computation more broadly. We also retain the router's top-1 expert in $\Fset(x)$.

Because every promotion has the same incremental cost $d_{\mathrm{ff}}-S$, the cumulative Top-$P$ prefix reaches $P_B$ with the fewest promotions and the lowest incremental channel-equivalent cost. The router top-1 inclusion can add one Full Expert beyond this prefix. The minimum-cardinality result in Appendix~\ref{app:theory} therefore applies to the underlying cumulative allocation rule before the top-1 inclusion. The resulting assignment defines the final mask $M_{P_B}(x)$.

\subsubsection{Mixed-Fidelity Execution and Observed-Mass Rescaling (\OMR)}

After \PAA\ assigns fidelity, Full and Light kernels evaluate their respective expert sets. With threshold $P_B$ fixed, we write $y_O(x)=y_O(x,M_{P_B}(x))$ for their aggregated token-specific response:
\begin{equation}
  y_O(x)=\sum_{i\in\Fset(x)}g_i(x)f_i(x)
  +\sum_{i\in\Lset(x)}g_i(x)f_i^S(x).
  \label{eq:mixed-aggregate}
\end{equation}
To model the leading scale distortion introduced by Light execution, we use a first-order proportional observation model. For each Light Expert, we write
\begin{equation}
  f_i^S(x)=c_i f_i(x)+\varepsilon_i(x),\qquad c_i\in[0,1],
  \label{eq:light-model}
\end{equation}
where $c_i$ is the calibration-derived Prefix Coverage and $\varepsilon_i(x)\in\mathbb{R}^{d}$ absorbs the residual directional and proportional mismatch not explained by this scalar approximation. Under this model, we assign unit observation coefficient to Full Experts and the calibrated coefficient $c_i$ to Light Experts. This yields the estimated gate-weighted Observed Mass
\begin{equation}
  m_O(x)=\sum_{i\in\Fset(x)}g_i(x)
  +\sum_{i\in\Lset(x)}g_i(x)c_i.
  \label{eq:observed-mass}
\end{equation}
Let $\epsilon_m>0$ be a numerical floor for the rescaling denominator and let $\widehat y(x)$ denote the recovered output. \OMR\ computes
\begin{equation}
  \widehat y(x)=\frac{y_O(x)}{\max(m_O(x),\epsilon_m)}.
  \label{eq:omr}
\end{equation}
\OMR\ corrects the leading scalar attenuation of the mixed-fidelity aggregate. It does not alter the aggregate direction or reconstruct components missing from the Light responses. Appendix~\ref{app:theory} characterizes the remaining error as the residual proportional mismatch normalized by the estimated Observed Mass.

Full and Light execution retain regular dense GEMM shapes. Outside the expert kernels, the online controller performs expert-level scalar scoring, sorting and cumulative selection over the routed top-$k$ set, accumulation of the estimated Observed Mass, and one hidden-vector rescaling per MoE layer.

\section{Experiments}
\label{sec:experiments}

\subsection{Setup}

We evaluate Qwen3-30B-A3B-Instruct-2507, Qwen3.6-35B-A3B, and Gemma-4-26B-A4B-it, covering different routing designs, expert granularities, active parameter counts, and model families \citep{yang2025qwen3,qwenteam2026qwen36,gemmateam2026gemma4}. For language modeling, we report WikiText-2 perplexity at sequence length 2048 on Qwen3 and Qwen3.6 \citep{merity2017pointer}. For downstream evaluation, we use seven tasks spanning multiple capability domains: PIQA for physical commonsense \citep{bisk2020piqa}, ARC-Easy and ARC-Challenge for science reasoning \citep{clark2018arc}, MATH-500 for mathematical reasoning \citep{hendrycks2021math}, GPQA-Diamond for graduate-level science reasoning \citep{rein2023gpqa}, and HumanEval and LiveCodeBench for code generation \citep{chen2021evaluating,jain2024livecodebench}. We report an unweighted average over these seven downstream tasks, with ARC-Easy and ARC-Challenge counted separately.

We evaluate target effective FFN pruning ratios from 10\% to 60\% in increments of 10\%. For each target ratio $\rho_B$, the promotion threshold $P_B$ is calibrated once on the calibration workload using Eq.~(\ref{eq:budget-calibration}) and then fixed throughout evaluation. All methods use BF16 weights and a common inference stack. Unless otherwise stated, the reported pruning ratios refer to channel-equivalent FFN reduction, as defined in Eq.~(\ref{eq:prune-ratio}); they are used as a common budget proxy and should not be interpreted as matched end-to-end latency.

We compare \method\ with router-score ranking, NAEE \citep{lu2024notall}, MoDES \citep{huang2026modes}, DiEP \citep{bai2025diep}, and ACE \citep{xu2026aceadaptivecalibrationfreeexpert}. Table~\ref{tab:main-results} reports results across all three models and six target pruning ratios, while additional Qwen3 comparisons are provided in the appendix. Because ACE skips selected routed experts whereas \method\ retains Light execution for non-promoted experts, the main comparison aligns methods by channel-equivalent FFN budget rather than wall-clock latency.

Component-level analysis is conducted on Qwen3.5-122B at 10\% and 15\% effective FFN pruning. WikiText-2 perplexity is reported separately, while the component-analysis mean is computed over six downstream accuracy tasks.

\subsection{Main results}

\begin{table}[H]
  \vspace{-3mm}
  \centering
  \caption{Average downstream accuracy (\%) over seven tasks at different effective FFN pruning ratios. ARC-Easy and ARC-Challenge are counted separately. Dense is excluded from compressed-method ranking; bold and underline denote the best and second-best compressed methods, respectively. $\Delta$ reports \method{} minus ACE at the same channel-equivalent FFN budget and does not represent a matched-latency comparison.}
  \label{tab:main-results}
  \footnotesize
  \setlength{\tabcolsep}{3.8pt}
  \begin{tabular}{@{}lrrrrrrrrr@{}}
    \toprule
    Model & Ratio & Dense & Score & NAEE & MoDES & DiEP & ACE & \method & $\Delta$ vs. ACE \\
    \midrule
    Qwen3-30B-A3B
      & 10\% & 80.67 & 79.69 & \underline{80.39} & 79.79 & 76.58 & \underline{80.39} & \textbf{80.77} & +0.38 \\
      & 20\% & 80.67 & 77.85 & 79.34 & 78.80 & 64.36 & \underline{80.25} & \textbf{80.50} & +0.25 \\
      & 30\% & 80.67 & 77.97 & 77.77 & 77.99 & 47.05 & \underline{79.77} & \textbf{79.79} & +0.02 \\
      & 40\% & 80.67 & 75.39 & 72.93 & 76.03 & 27.44 & \underline{78.21} & \textbf{78.50} & +0.29 \\
      & 50\% & 80.67 & 66.69 & 64.40 & 56.61 & 3.96 & \underline{74.30} & \textbf{77.13} & \textbf{+2.83} \\
      & 60\% & 80.67 & 37.64 & 43.44 & 39.15 & 3.62 & \underline{63.35} & \textbf{66.16} & \textbf{+2.81} \\
    \midrule
    Qwen3.6-35B-A3B
      & 10\% & 81.17 & \textbf{81.66} & 81.27 & 80.86 & 79.18 & \underline{81.41} & \underline{81.41} & +0.00 \\
      & 20\% & 81.17 & 80.51 & 80.99 & 80.59 & 76.91 & \underline{81.46} & \textbf{81.59} & +0.13 \\
      & 30\% & 81.17 & 78.41 & 79.01 & 78.19 & 72.73 & \underline{79.89} & \textbf{80.31} & +0.42 \\
      & 40\% & 81.17 & 74.61 & 74.84 & 75.74 & 66.16 & \underline{78.79} & \textbf{79.31} & +0.52 \\
      & 50\% & 81.17 & 67.45 & 67.50 & 71.42 & 56.42 & \underline{75.57} & \textbf{76.38} & \textbf{+0.81} \\
      & 60\% & 81.17 & 54.66 & 53.42 & 69.04 & 32.27 & \underline{70.70} & \textbf{71.50} & \textbf{+0.80} \\
    \midrule
    Gemma-4-26B-A4B-it
      & 10\% & 81.63 & 80.59 & 80.67 & 80.82 & 79.61 & \underline{81.59} & \textbf{81.90} & +0.31 \\
      & 20\% & 81.63 & 80.14 & 80.73 & 80.63 & 78.66 & \underline{81.28} & \textbf{81.34} & +0.06 \\
      & 30\% & 81.63 & 78.19 & 77.97 & 78.42 & 75.90 & \underline{80.15} & \textbf{80.57} & +0.42 \\
      & 40\% & 81.63 & 76.10 & 73.84 & 77.84 & 72.14 & \underline{79.51} & \textbf{79.89} & +0.38 \\
      & 50\% & 81.63 & 71.14 & 68.28 & 38.74 & 30.83 & \underline{77.11} & \textbf{78.16} & \textbf{+1.05} \\
      & 60\% & 81.63 & 64.05 & 57.36 & 26.86 & 18.13 & \underline{72.11} & \textbf{73.36} & \textbf{+1.25} \\
    \bottomrule
  \end{tabular}
\end{table}

Table~\ref{tab:main-results} shows that \method\ matches or exceeds ACE at every evaluated model--budget pair. The margin is small at mild compression but becomes substantially larger as the budget tightens. At 50\% and 60\% effective FFN pruning, \method\ improves the seven-task average over ACE by 2.83 and 2.81 points on Qwen3, 0.81 and 0.80 points on Qwen3.6, and 1.05 and 1.25 points on Gemma4, respectively.

\begin{figure}[t]
  \centering
  \includegraphics[width=\linewidth]{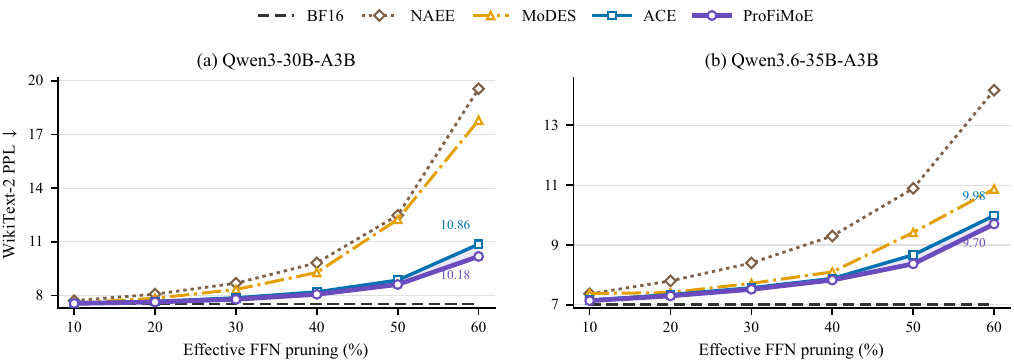}
  \caption{WikiText-2 perplexity across effective FFN pruning ratios on Qwen3-30B-A3B and Qwen3.6-35B-A3B. BF16 denotes the unpruned model; panels use model-specific y-axis ranges. Lower is better.}
  \label{fig:wikitext2-ppl}
\end{figure}

Figure~\ref{fig:wikitext2-ppl} compares language-modeling quality across the same six pruning ratios on Qwen3 and Qwen3.6. We report BF16 together with NAEE, MoDES, and ACE.

Among the compressed methods shown in Figure~\ref{fig:wikitext2-ppl}, \method\ achieves the lowest perplexity at every evaluated budget, with a tie with ACE at 10\% on Qwen3. At 60\% effective FFN pruning, \method\ reduces perplexity from 10.86 to 10.18 relative to ACE on Qwen3 and from 9.98 to 9.70 on Qwen3.6.

The high-compression trend is consistent across the three architectures: at both 50\% and 60\% effective FFN pruning, \method\ attains the highest seven-task average among the compressed methods for every model. This pattern is consistent with the motivation for full-or-light execution. As the Full-execution budget becomes more restrictive, full-or-zero methods discard responses from a larger fraction of routed experts, whereas \method\ retains a structured Light response from non-promoted experts. The larger margins observed in this regime therefore provide evidence that preserving partial routed responses can become increasingly valuable under aggressive compression.

\subsection{Component ablations}
\enlargethispage{2\baselineskip}

\begin{table}[H]
  \centering
  \caption{Cumulative ablation of \PAA\ and \OMR\ on Qwen3.5-122B at 10\% and 15\% effective FFN pruning. Components are added from left to right. Mean accuracy is the unweighted average over six downstream accuracy tasks, excluding WikiText-2 perplexity. Bold denotes the best compressed configuration at each budget.}
  \label{tab:ablation}
  \small
  \setlength{\tabcolsep}{4.2pt}
  \begin{tabular}{@{}lrrrrrrr@{}}
    \toprule
    & & \multicolumn{3}{c}{10\% pruning} & \multicolumn{3}{c}{15\% pruning} \\
    \cmidrule(lr){3-5}\cmidrule(l){6-8}
    Task & Dense & ACE & +\PAA & +\OMR & ACE & +\PAA & +\OMR \\
    \midrule
    PIQA $\uparrow$ & 94.50 & 94.04 & \textbf{94.50} & \textbf{94.50} & 93.93 & 94.10 & \textbf{94.28} \\
    ARC-Easy $\uparrow$ & 95.12 & 95.13 & \textbf{95.14} & \textbf{95.14} & 95.08 & \textbf{95.11} & \textbf{95.11} \\
    ARC-Challenge $\uparrow$ & 96.16 & 96.10 & 96.11 & \textbf{96.16} & 95.48 & 96.04 & \textbf{96.08} \\
    GPQA-Diamond $\uparrow$ & 53.54 & 51.14 & 53.34 & \textbf{53.48} & 48.99 & 53.01 & \textbf{53.27} \\
    MATH-500 $\uparrow$ & 87.20 & 86.50 & 87.00 & \textbf{87.40} & 85.50 & 86.40 & \textbf{87.00} \\
    HumanEval $\uparrow$ & 95.73 & 94.36 & 95.38 & \textbf{95.49} & 93.59 & 94.13 & \textbf{95.36} \\
    \midrule
    WikiText-2 PPL $\downarrow$ & 5.27 & 5.41 & 5.29 & \textbf{5.28} & 5.59 & 5.34 & \textbf{5.31} \\
    Mean accuracy $\uparrow$ & 87.04 & 86.21 & 86.91 & \textbf{87.03} & 85.43 & 86.47 & \textbf{86.85} \\
    \bottomrule
  \end{tabular}
\end{table}

Table~\ref{tab:ablation} evaluates the contributions of \PAA\ and \OMR\ by adding them cumulatively to the ACE baseline. \PAA\ provides the larger share of the recovery in both settings: mean accuracy increases from 86.21 to 86.91 at 10\% pruning and from 85.43 to 86.47 at 15\% pruning. This improvement is consistent with the role of Promotion Utility in reallocating Full execution toward routed experts that benefit more from promotion.Adding \OMR\ further improves mean accuracy to 87.03 and 86.85, respectively. At 10\% pruning, the complete configuration nearly recovers the Dense average (87.03 vs.\ 87.04). WikiText-2 perplexity follows the same cumulative trend, improving from 5.41 to 5.29 to 5.28 at 10\% pruning and from 5.59 to 5.34 to 5.31 at 15\%. Together, these results show that the two components play complementary roles: \PAA\ produces the primary gain through promotion-aware allocation, while \OMR\ provides additional recovery by calibrating the mixed-fidelity aggregate.

\subsection{End-to-End Inference Efficiency}

To examine whether the channel-equivalent FFN reduction translates into practical inference gains, we measure end-to-end latency on Qwen3-30B-A3B at 60\% effective FFN pruning using an NVIDIA A100 GPU. We report time to first token (TTFT) and time per output token (TPOT) under different input lengths and batch sizes, with lower values indicating better efficiency.

\begin{table}[H]
  \begin{minipage}[t]{0.53\linewidth}
  \vspace{0pt}
  \caption{End-to-end inference efficiency on Qwen3-30B-A3B at 60\% effective FFN pruning using an NVIDIA A100 GPU. Lower is better; BF16 denotes the uncompressed baseline.}
  \label{tab:efficiency}
  \centering
  \small
  \setlength{\tabcolsep}{3pt}
  \begin{tabular}{rrrrrr}
    \toprule
    & & \multicolumn{2}{c}{TTFT (ms) $\downarrow$} & \multicolumn{2}{c}{TPOT (ms/tok) $\downarrow$} \\
    \cmidrule(lr){3-4}\cmidrule(lr){5-6}
    Length & Batch & BF16 & \method & BF16 & \method \\
    \midrule
    256  & 1 & 143.3 & \textbf{101.3} & \textbf{34.8} & 35.2 \\
    512  & 1 & 188.7 & \textbf{123.3} & \textbf{55.8} & 61.1 \\
    1024 & 1 & 266.1 & \textbf{131.1} & 87.1 & \textbf{70.5} \\
    1024 & 2 & 300.9 & \textbf{168.8} & 96.2 & \textbf{74.4} \\
    1024 & 4 & 340.4 & \textbf{198.0} & 129.8 & \textbf{103.8} \\
    \bottomrule
  \end{tabular}
  \end{minipage}\hfill
  \begin{minipage}[t]{0.43\linewidth}
  \vspace{0pt}
  \raggedright
  \method\ reduces TTFT by 29.3–50.7\% across all settings. At length 1024, it reduces TPOT by 19.1\%, 22.7\%, and 20.0\% for batch sizes 1, 2, and 4, respectively.For shorter inputs at batch size 1, TPOT is comparable to or slightly higher than BF16, suggesting that the reduction in expert computation is not yet sufficient to amortize fixed execution overhead in these smaller workloads. Overall, these results show that the proposed 60\% channel-equivalent FFN reduction can translate into substantial wall-clock gains, particularly for longer-context and larger-batch inference.

  \end{minipage}
\end{table}

\section{Conclusion}

We introduced \textbf{ProFiMoE}, a post-routing multi-fidelity inference framework that replaces conventional full-or-zero expert execution with \textbf{full-or-light} execution. This change leads to a different allocation objective: instead of ranking routed experts only by their Full Contribution, ProFiMoE uses \textbf{Promotion Utility}, which measures the marginal response recovered by upgrading an expert from Light to Full. ProFiMoE realizes this principle through Promotion-Aware Allocation (PAA) for token-adaptive fidelity assignment and Observed-Mass Rescaling (OMR) for calibrating the resulting mixed-fidelity response.Across three MoE architectures and pruning ratios from 10\% to 60\%, ProFiMoE consistently improves quality under channel-equivalent FFN budgets, with the largest gains under aggressive compression. On A100, ProFiMoE further achieves up to 50.7\% lower TTFT and 22.7\% lower TPOT at 60\% effective FFN pruning. Future work may extend the current expert-level Fidelity Gap, shared Light width, and scalar OMR toward token-conditioned fidelity estimation, heterogeneous Light widths, and direction-aware correction. More broadly, our results suggest that post-routing MoE compression can be viewed as a fidelity-allocation problem rather than a binary expert-retention problem.

\section*{AI use statement}
Generative AI tools assisted with language editing, equation transcription, LaTeX preparation, and presentation checks. They were not used to generate experimental results. The authors remain responsible for the technical content, evidence, and disclosures.

\section*{Reproducibility statement}
The routed-MoE setting, Full/Light cost, Promotion Utility, Light Subnet construction, \PAA\ allocation, and \OMR\ rescaling are specified in Section~\ref{sec:method}. Appendix~\ref{app:theory} provides the analytical characterization and proofs. The final artifact will include calibration protocol, exact model revisions, task configurations, seeds where applicable, and the matched-compute measurements identified in Section~\ref{sec:experiments}.

\bibliography{references}
\bibliographystyle{iclr2027_conference}

\appendix

\section{Analytical Characterization}
\label{app:theory}

\subsection{Promotion-utility residual bound}

\begin{proposition}[Promotion-utility residual bound]
For any Full/Light mask $M$,
\begin{equation}
  \lVert y^*(x)-y_O(x,M)\rVert_2\leq\sum_{i:M_i=0}R_i(x).
  \label{eq:prop-residual}
\end{equation}
\end{proposition}
Substituting Eq.~(\ref{eq:observed-output}) into Eq.~(\ref{eq:full-output}) leaves only Light-executed experts. Applying the triangle inequality gives
\begin{align}
  \lVert y^*-y_O\rVert_2
  &=\left\lVert\sum_{i:M_i=0}g_i(f_i-f_i^S)\right\rVert_2\\
  &\leq\sum_{i:M_i=0}g_i\lVert f_i-f_i^S\rVert_2
  =\sum_{i:M_i=0}R_i.
\end{align}
This bound does not equate the sum of Promotion Utilities with the actual output error, since residual vectors from different experts can interact or cancel. Instead, it provides an additive upper-bound decomposition of the mixed-fidelity residual and motivates Promotion Utility as a per-expert allocation signal.

\subsection{Minimum equal-cost cumulative allocation}

\begin{proposition}[Minimum equal-cost coverage of the cumulative rule]
Consider the cumulative Top-$P$ allocation rule before the router top-1 inclusion. Assume all experts use the same Light Subnet width $S$, so each Light-to-Full promotion has incremental cost $d_{\mathrm{ff}}-S$. For any nonnegative normalized promotion scores $p_i$, the descending cumulative Top-$P$ prefix contains the fewest promoted experts among all subsets whose total promotion mass is at least $P_B$.
\end{proposition}
Let $p_{(1)}\geq\cdots\geq p_{(k)}\geq0$. Among all sets of cardinality $m$, the descending prefix maximizes total promotion mass because replacing any selected lower-ranked element with an unselected higher-ranked element cannot reduce the sum. If the shortest prefix reaching $P_B$ has size $m^*$, no subset with fewer than $m^*$ experts can reach the same threshold. Since every promotion has equal incremental cost $d_{\mathrm{ff}}-S$, the prefix also minimizes incremental channel-equivalent cost.

The deployed allocation additionally forces the router's top-1 expert to execute in Full. If that expert is not already in the cumulative prefix, the top-1 inclusion adds one Full Expert beyond the minimum-cardinality solution characterized above.

\subsection{Error propagation in the Promotion-utility proxy}

For analysis, define the unstabilized Fidelity Gap
\begin{equation}
  \eta_i^\star(x)=
  \frac{\lVert f_i(x)-f_i^S(x)\rVert_2}
  {\lVert f_i(x)\rVert_2},
  \qquad \lVert f_i(x)\rVert_2>0.
  \label{eq:unstabilized-gap}
\end{equation}
Then $R_i(x)=C_i(x)\eta_i^\star(x)$ exactly. The implementation uses the stabilized denominator $\lVert f_i(x)\rVert_2+\epsilon$ in Eq.~(\ref{eq:fidelity-gap}) for numerical robustness; the analysis below uses $\eta_i^\star(x)$ to expose the exact multiplicative structure.

Let $\widehat C_i(x)=g_i(x)a_i^{\mathrm{ACE}}$ denote the estimated Full Contribution and let $\widehat\eta_i=\widetilde h_i$ denote the corresponding pre-execution Fidelity-Gap estimate. Thus, $\widehat R_i^{\mathrm{PAA}}(x)=\widehat C_i(x)\widehat\eta_i$. Suppose their relative errors satisfy
\begin{align}
  (1-\delta_C)C_i(x)&\leq \widehat C_i(x)\leq(1+\delta_C)C_i(x),\nonumber\\
  (1-\delta_\eta)\eta_i^\star(x)&\leq \widehat\eta_i\leq(1+\delta_\eta)\eta_i^\star(x),
\end{align}
where $\delta_C,\delta_\eta\in[0,1)$. Multiplying the two bounds gives
\begin{equation}
  (1-\delta_C)(1-\delta_\eta)R_i(x)
  \leq \widehat R_i^{\mathrm{PAA}}(x)
  \leq (1+\delta_C)(1+\delta_\eta)R_i(x).
  \label{eq:proxy-product}
\end{equation}
This bound characterizes error propagation through the product: the quality of the Promotion Utility proxy depends directly on the quality of its contribution and Fidelity-Gap estimates. The decomposition motivates separate correlation and heterogeneity diagnostics for the two factors.

\subsection{OMR as a first-order scalar correction}

Define the residual mismatch of the proportional observation model as
\begin{equation}
  \xi(x)=y_O(x)-m_O(x)y^*(x).
  \label{eq:mismatch}
\end{equation}
When $m_O(x)>\epsilon_m$, Eq.~(\ref{eq:omr}) gives
\begin{equation}
  \widehat y(x)-y^*(x)=\frac{\xi(x)}{m_O(x)},
  \qquad
  \lVert\widehat y(x)-y^*(x)\rVert_2
  =\frac{\lVert\xi(x)\rVert_2}{m_O(x)}.
  \label{eq:rescaling-error}
\end{equation}
Thus, \OMR\ removes the scalar attenuation represented by the estimated Observed Mass; mismatch not captured by this scalar model remains in $\xi(x)$.

For $y_O(x)\neq 0$, the oracle scalar minimizing $\lVert\beta y_O(x)-y^*(x)\rVert_2$ is
\begin{equation}
  \beta^*(x)=
  \frac{\langle y^*(x),y_O(x)\rangle}
  {\lVert y_O(x)\rVert_2^2}.
  \label{eq:oracle-rescaling}
\end{equation}
When the mixed-fidelity response is well approximated by scalar attenuation, $y_O(x)\approx m_O(x)y^*(x)$, the \OMR\ factor $1/m_O(x)$ approaches this oracle scalar. \OMR\ is therefore a first-order scale correction rather than a general reconstruction of the Full-execution output.

\end{document}